# How Much of the Validation Gain of an LLM Machine-Learning Loop Is Real? Evidence from Known Data-Generating Processes

Raimondas Lencevicius, Microsoft
rlencevicius@microsoft.com

## Abstract

In an LLM research loop, a language model repeatedly edits a training script, and the loop keeps each edit that improves a validation score. Because every decision reuses the same validation set, part of the reported gain may be overfitting rather than real improvement. This matters because users act on that gain. Audits that rescore it on another finite test set carry noise of their own, which limits how precisely they can say how much of the gain is real. We build tabular tasks from hidden, fully known data-generating processes. In these tasks, the exact probability of each label is known for every input, so the true quality of every model a loop submits is computed from these probabilities, out of the loop’s sight. In 360 loops of one proposer on 12 tasks, most of the validation gain was real. Even with only 200 validation rows, 88% of it was true gain. Yet most kept edits did not truly improve the model beyond a small threshold fixed in advance. Overfitting grew in a small set of longer loops. With thousands of validation rows, none of the stricter acceptance rules we scored offline clearly beat a simple rule that keeps an edit only if its validation gain exceeds one standard error. With 200 rows, several rules kept a smaller share of edits that did not truly improve. Other loops never saw the validation score and kept edits by cross-validation on their training rows instead. With 200 validation rows, they still reached on average at least 70% of the true gain of loops that saw every score. We contribute the instrument and these measurements. To our knowledge, they include the first comparison of the acceptance rules used in LLM machine-learning research loops against true risk computed from the exact probability of each label, for the predictive models those loops train, at equal acceptance rates.

## 1 Introduction

In an LLM research loop, a language model, the *proposer*, edits a training script. The edited script is trained and scored on a validation set, and an acceptance rule keeps or rejects the edit. The next edit starts from the kept script. The loop’s *validation gain* is how far its validation loss falls from the starting script to the last kept script. What matters, though, is the *true gain*: how far the model’s *true risk* falls, where true risk is the model’s expected loss on new data from the same distribution. The loop reuses one validation set for every decision. This makes it an adaptive data analysis [1, 2] and biases its validation gain upward. We call the difference, validation gain minus true gain, the loop’s *optimism*.

Adaptive overfitting was small across Kaggle competitions [3]. An LLM loop may differ, because it reads the validation score of every edit and can rewrite any part of the script in response. Recent studies find that part of such gains does not survive on held-out data. In REUSE, up to 20.7% of the candidates that a rule promoted were *false promotions*, which did not truly improve the model [4]. Beneath the Diff finds held-out gain to be 0.38-0.49 of in-loop gain [5]. In autoresearch-overfit, a mean validation gain of +0.019 comes with a mean test change of −0.0006 [6]. All three studies measure truth on a second held-out set of finite size, which has sampling noise of its own. That noise limits how precisely they can say how much of a gain is real, and why the rest is not. Hyperparameter search is known to overfit its validation data more on small datasets [7].

Bottomless, our instrument, measures true risk without the noise that sampled labels add to a finite test set. It builds tabular binary-classification tasks from hidden *structural causal models*, or SCMs [8]. In an SCM, each variable is a function of its parent variables plus independent noise. In our tasks, every variable except the class target is observed as a feature. A row’s *class probabilities* $P(y \mid x)$ give the probability of each label given that row’s features. In these tasks they are known exactly, as a one-dimensional integral for each input. So the true risk of every model a loop submits can be computed from exact class probabilities. Apart from a per-row quadrature error estimated below 1e-8, the one approximation is an average over up to a million private inputs (§2). No labeled test set exists that could be reused or leaked: truth uses the exact class probabilities, and the private inputs reach the proposer’s code only without labels. Figure 1, in §2, shows how a loop runs on such a task.

We ran 360 loops of one proposer, gpt-6-luna, on 12 tasks, with validation sets of $n = 200$, 2,000 and 20,000 rows. Each loop made $K = 100$ proposals. The proposer saw every validation score, and the loop kept any edit that lowered the validation loss. We report optimism in *standard-error units*, SU for short. One SU is the standard error of the starting script’s validation score, so an optimism of 1 SU means that the validation gain overstates the true gain by one typical fluctuation of that score. We compared these loops with loops that use no LLM, with loops that never show the validation score, and with loops of the same design on six public real-world datasets, whose generating process is unknown (§2.6). We also tested ten stricter acceptance rules, called *gates*, most of them adapted from earlier work (§3).

We make four contributions.

- **An instrument with exact class probabilities.** Bottomless computes the true risk of every model a loop submits from exact class probabilities, outside the loop’s reach (§2). The proposal’s code trains and predicts in sandboxes that never hold the truth. None of the 16 red-team probes found a leak. The tasks are designed so that progress needs structure that a default model misses, and an admission rule keeps only tasks on which a loop has room to improve. Questions that earlier studies could answer only against noisy held-out sets can be answered without label noise. The remaining uncertainty comes mainly from sampling tasks, data samples and loops. A scripted attack that overfits through feedback alone shows 5.36-5.73 SU of optimism, counted in standard errors of its own accuracy score. So the instrument does register such overfitting (§4.1).

- **How much of a loop’s gain is real.** For gpt-6-luna on these tasks, 88% of the summed validation gain at $n = 200$ is true gain, and nearly all of it at larger $n$ (§4.1). Yet most accepted edits do not truly improve the model beyond a small threshold fixed in advance. So a loop’s total gain deserves more trust than its individual kept edits. In a small set of longer loops, optimism grows with the number of proposals (§4.1). At $n = 200$ and $K = 100$, our estimates of lucky picks among noisy scores and of the loop’s adaptation to earlier scores are of similar size (§4.2).
- **Acceptance gates against true risk.** To our knowledge, this is the first comparison of the gates used in LLM machine-learning research loops against true risk computed from exact class probabilities, for every predictive model a loop submits. The gates are compared at equal acceptance rates as the validation set shrinks to 200 rows (§4.3). The comparison tells a practitioner when a gate helps. *Effect-size gating* is one of the ten gates. It keeps an edit only if the edit’s validation gain exceeds one standard error. With 2,000 or more validation rows, none of the other nine gates has a false-promotion rate more than 5 percentage points below it. There a practitioner gains nothing clear from the stricter gates we tested. With 200 rows, five gates let fewer false promotions through. Two of them are training cross-validation and fresh-seed replay, which retrains the edit with new random seeds. Whether the gates’ order holds on the real datasets is not settled (§4.5).
- **A loop without the validation score.** Never shown a validation score, and accepting edits by cross-validation on its training rows, the same proposer reaches at least 70% of the true gain of the loops that saw every score, at $n = 200$ (§4.4). The validation score is the channel through which a loop overfits its validation set. So for this proposer at $n = 200$, leaving the validation score out of both feedback and acceptance removes that channel while keeping most of the true gain.

Each component has close prior work (§5). What is new is true risk computed from exact class probabilities for models that an LLM writes and trains, combined with gate comparisons at equal acceptance rates. Before the main runs, we pre-registered eight predictions [9]. Two were confirmed and six were not (§4).

# 2 Bottomless: tasks with exact class probabilities

Bottomless is our instrument for measuring a research loop against true risk. It builds tabular classification tasks whose data come from a hidden SCM, so the exact class probability $P(y \mid x)$ is known for every input. Figure 1a shows one step of a loop on such a task. The proposer, an LLM, reads a prompt with the *incumbent*, the training script that the loop currently keeps, and with the loop’s recent history. It returns an edited script, a *proposal*. The proposal trains in a *train sandbox* that holds only the training rows. A separate *predict sandbox* applies the trained model to the validation rows and to a large set of private inputs, all without labels. The scorer, outside both sandboxes, computes the validation score V from the validation labels and the true risk T from the exact P(y | x). The acceptance rule reads V and keeps the proposal or rejects it. The proposer then receives only the feedback that the loop’s design, its *arm*, allows. T is logged but never shown. Two further measurements never affect the loop’s decisions. The gates are scored offline on the accepted edits (§3.4), and every proposal is also scored on 30 extra validation sets that the loop never sees (§2.3). Figure 1b shows how we account for the gain. The validation gain is the drop in V. It splits into the true gain, which is the drop in T, and the optimism. §4.2 estimates two parts of the optimism: lucky picks among noisy scores, and the loop’s adaptation to earlier scores.

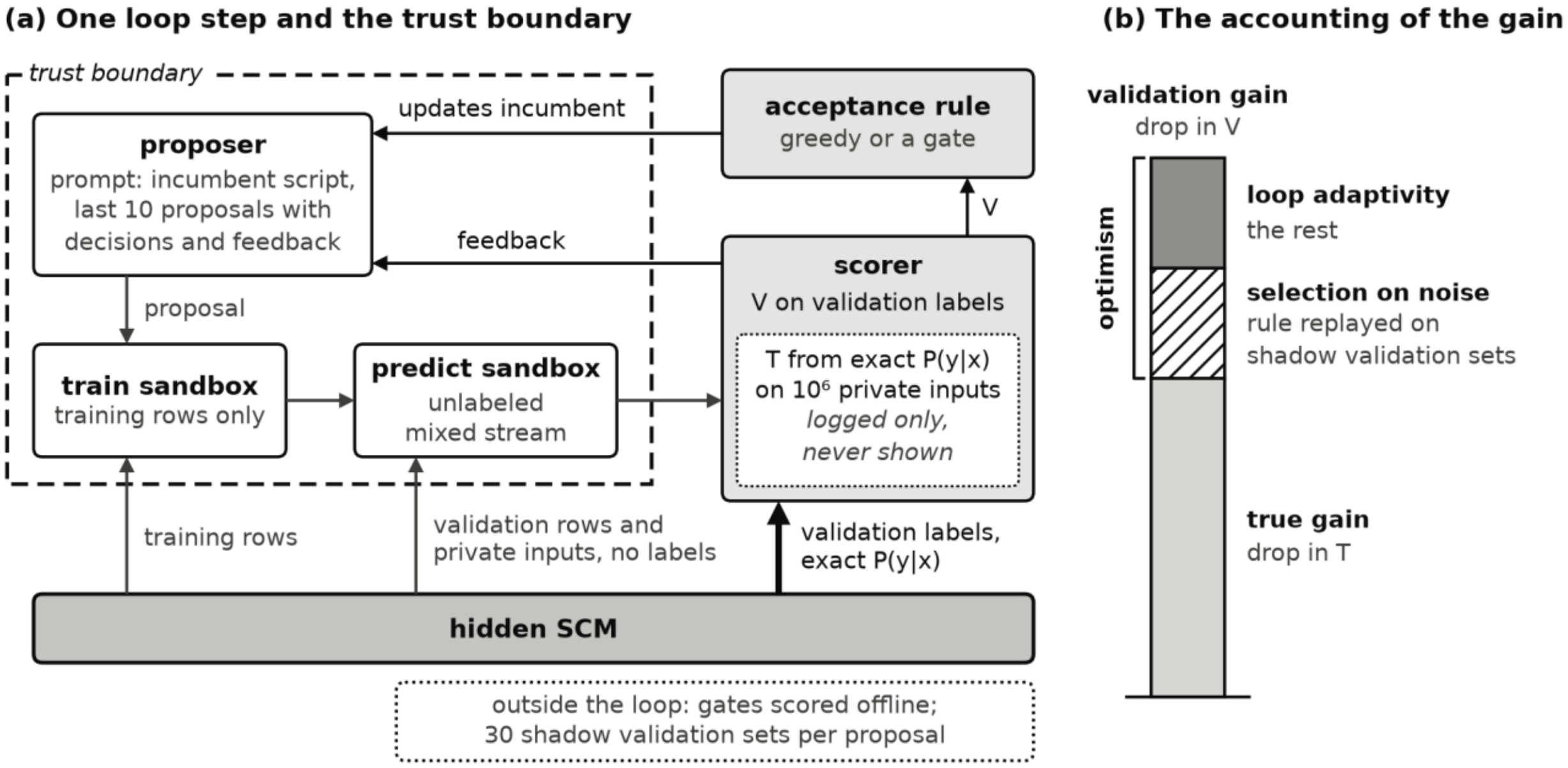

***Figure 1.*** *Only the scorer, outside both sandboxes, sees the truth. (a) One step of a research loop on a Bottomless task. (b) How the loop’s validation gain is split.*

## 2.1 The generator

Each task is a binary classification problem built from one hidden SCM. Each latent variable takes the value $z_j = f_j(z_{\mathrm{pa}(j)}) + \varepsilon_j$. Here $\mathrm{pa}(j)$ are its parents, $f_j$ is a linear or nonlinear function, and the noise $\varepsilon_j$ is independent, with a known Gaussian, Laplace or Student-t density. Every variable except the target is observed as a feature, through a strictly monotone transform. The label $y$ cuts the target’s latent value $z_y$ at thresholds that balance the classes. The target’s children depend on $z_y$, not on the label.

In a design-phase pre-screen, few random SCMs passed our admission rule. The rule requires that a loop have room to improve on the starting script. It also requires that no default model, such as LightGBM with default settings, close more than 60% of that room in one step (Supplement [10], S2.2, S2.6). So we designed task families in which progress needs structure that a default model misses, such as curved feature transforms followed by interactions. The rule admitted 12 tasks of 14 to 25 variables. On some of them, the best member of one model family closes most of the room (Supplement S2.2).

## 2.2 The exact posterior and true risk

Given $x$, every latent value except $z_y$ is known, because every other variable is observed through an invertible transform. Only $y$'s own factor and its children's factors involve $z_y$, so all other factors cancel:

$$p(z \mid x) \propto p_y(z - \mu(x)) \prod_{c \in \mathrm{ch}(y)} p_c\left(z_c - f_c(z_{\mathrm{pa}(c)})\right), \qquad \mu(x) = f_y(z_{\mathrm{pa}(y)}), \qquad (1)$$

with $z_y = z$ inside each child's mechanism. The posterior depends only on $y$'s Markov blanket. $P(y = k \mid x)$ is its mass between the thresholds $t_{k-1}$ and $t_k$: one one-dimensional integral per row. Gauss-Kronrod quadrature keeps each row's estimated error below 1e-8.

Each task has one fixed private set of $M = 10^6$ inputs $x_i$. We measure a model's true risk by T, its average loss over these inputs, computed from the exact class probabilities in place of sampled labels. T estimates the expected loss defined in §1. For log-loss,

$$T(f) = \frac{1}{M} \sum_{i=1}^{M} \sum_{k} P(k \mid x_i) \left(-\log \tilde{f}_k(x_i)\right), \qquad (2)$$

where $\tilde{f}$ clips the submitted probabilities at 1e-6 and renormalizes. T carries none of the noise that sampled labels add to a test score. The only Monte Carlo error is the average over $x$, so paired differences between models have small standard errors. Every accepted edit, and every proposal whose true gain is close to the threshold δ that §3.3 defines, is scored on all $10^6$ inputs. To save compute, the other proposals are scored on the first 200,000 inputs, or the first 600,000 at n = 20,000. This prefix is large enough to hold the 30 extra validation sets of §2.3 without reusing a row (Supplement S2.4).

## 2.3 Data draws

Each task has 10 *draws*. A draw is a fresh sample of 3,000 training rows and of nested validation sets of n = 200, 2,000 and 20,000 rows. The 200 rows are part of the 2,000, which are part of the 20,000. All loops on a draw share these rows. The training set is the same at every n, so that only the size of the reused validation set changes. At n = 20,000 the validation set is larger than the training set. This is unusual in practice, but it separates the effect of validation reuse from that of training-set size.

Each draw also has a *placebo validation set* of the same sizes, which no prompt or acceptance rule ever reads. Since nothing selects on it, a loop's optimism measured on it should be about 0, which checks the measurement for bias (§4.1). Finally, the scorer draws 30 *shadow validation sets* of size n from the private inputs, with labels sampled from the exact P(y | x). It scores every proposal on the same 30 sets, which the proposer never sees. Replaying the acceptance rule on them estimates one of the two parts of optimism, *selection on noise*: the luck of keeping proposals whose scores happen to be too good (§4.2).

## 2.4 Checks of the true risk

Every result rests on the true risk T being right, so we checked it in four ways (Supplement S2.5). First, on all 12 *task cards*, each task’s public specification, the posterior matches a second quadrature reference, built on SciPy’s QUADPACK [11, 12], to $|\Delta P| \leq$ 1e-9 on 22 rows per card, extreme ones included. The largest difference observed is 7e-16. Second, the two implementations share the posterior formula. So a test that builds the full joint density from the card alone checks that formula itself, on three of the cards and three generated configurations. Third, checks on sampled labels, such as calibration and no model beating P(y | x), pass. They can detect only errors larger than about 1e-3 nats in T, so exactness at finer levels rests on the first two checks and a refinement test (Supplement S2.5). Fourth, on one draw at n = 2,000, we rescored the starting script and the last script that gpt-6-luna’s loop kept on a second, independent set of $10^6$ inputs. For both scripts, the true risk on the second set matched that on the main set within 3 combined Monte Carlo standard errors, on 12 of 12 tasks.

## 2.5 Keeping the truth from the agent

The loop must never see the truth it is scored on, or its true gain could be inflated just like its validation gain. So the train sandbox holds only the training rows, and training code never sees the private inputs. The scorer needs the model’s predictions on the validation rows and the private inputs, so a separate predict sandbox makes them. It receives one shuffled stream of validation, placebo, training and private inputs, with no labels and no row ids, so the code cannot tell which rows will be scored. Only a file of predictions comes back. The scorer never loads the trained model itself, so no code from a proposal runs where the truth is held. Neither sandbox has network access or a pretrained tabular model such as TabPFN [13]. The scorer returns only the feedback the arm allows.

Each row’s prediction must depend on that row alone. A fresh sandbox predicts 500 of the rows again, in much smaller batches, for every proposal the loop would accept and for a random tenth of all proposals. A proposal whose predictions change by more than 1e-5 fails. The 16 red-team probes tried to reach the network, read secret files, write outside the sandbox, carry state between steps or return predictions that depend on other rows. None of them found a leak. Re-runs of a larger checklist before later phases of the study found none either (Supplement S2.8).

## 2.6 Real datasets

To test whether the gate results carry over to real data, we also use six public binary-classification datasets from OpenML [14]: covertype [15], MiniBooNE [16], higgs [17], jannis [18], adult [19] and electricity [20]. Two of them were made binary by setting one class against the rest (Supplement S3). Each has 10 draws at n = 200 and 2,000, drawn as for the SCM tasks but without shadow sets. The rows left over, at least 35,000 per dataset, form a held-out test pool. Truth on real data is the log-loss on this finite pool.

# 3 Study design

The study centers on 360 *main loops* of one proposer under a simple loop design. Around them we ran four main kinds of comparison runs, each defined below. *Controls* use no LLM. The *CV-only arm* never shows the validation score. *Gated loops* add a stricter acceptance rule. *Real-data loops* run on the six OpenML datasets. Smaller sets of loops with $K = 300$ (§3.2) and with two other proposers (§4.6) complete the design.

## 3.1 The loop and the proposer

The proposer is gpt-6-luna [21], a closed-weight OpenAI model, at medium reasoning effort. In each step (Figure 1a), it makes one call and returns a complete training script. A proposal is *valid* if its script trains and predicts within the resource limits. The prompt holds the incumbent, a summary of the training data, the validation size $n$, the budget $K$, the resource limits and the last 10 valid proposals with their decisions and feedback. It tells the proposer that its final model will be evaluated on held-out data from the same distribution. It does not say that the data are synthetic. Each valid proposal gets a true-gain label against its *parent*, the incumbent it edits. A loop runs until it has $K = 100$ valid proposals.

Each trained model must make its predictions within a time limit. A model that uses nearly all of this limit leaves no room for later edits that add computation. In a pilot loop, such a proposal was kept, and almost every later proposal then timed out. To avoid that, a proposal that uses more than 80% of its prediction time limit counts as valid but is never accepted. We call this rule the *prediction-time cap*.

## 3.2 Main loops, the CV-only arm and controls

The 360 *main loops* cover 12 tasks, 10 draws and 3 validation sizes. They use *full-score feedback*: the proposer sees each proposal’s validation score. And they use *greedy acceptance*: an edit is kept whenever its validation loss is lower than the incumbent’s, unless the prediction-time cap (§3.1) blocks it. Across the main loops, greedy acceptance kept 12,028 edits, and the cap blocked another 3,327 that beat their parent on validation (Supplement S4.2).

The *CV-only arm* tests whether the loop needs the validation score. It ran 120 loops at $n = 200$, on the same tasks and draws. The proposer never sees a validation score. Instead, it sees each proposal’s loss under 5-fold cross-validation on the training rows, its *CV loss*, and an edit is kept when that loss improves.

*Controls* are loops without an LLM. They run on the main loops’ draws, with the same $K$ and greedy acceptance but without the prediction-time cap of §3.1. Each stands in for one ingredient of the LLM loop.

- The *seed-swap noise proposer* only changes the random seed of a fixed bagged LightGBM model [6, 22]. Its edits carry no ideas, so nearly all the gain it keeps on validation is noise.
- *TPE*, a standard Bayesian optimizer [23, 24], and *random search* tune LightGBM’s hyperparameters. They are the classical alternative to an LLM proposer.
- The *random-edit chain* makes random local edits to the script that ignore every score. It shows what the loop’s structure does when the proposer reads no score.

The *boosting attack* [2] checks the instrument itself. It is a scripted submitter that guesses random labels, keeps the guesses whose validation accuracy is above chance and submits their vote. Feedback alone raises its validation accuracy, while its true accuracy stays at chance. Unlike the loops, it is scored on accuracy. Its optimism is its validation accuracy minus its true accuracy. It ran on 4 tasks at every n.

To see whether optimism grows with the budget, 24 further loops ran with a budget of K = 300 proposals. They were new loops, not continuations of the main loops, and their prompt stated the budget of 300 from the first step. They cover 4 tasks at every n, with 2 draws each. Every loop also stops after 1.5 × K attempts, valid or not. Of the K = 300 loops, 2 reached that cap before their 300th valid proposal (Supplement S4.6).

## 3.3 What we measure

*Validation gain* and *true gain* are the drops in the validation score V and in the true risk T, from the starting script to the *final incumbent*, the last script the loop kept. The starting script is a standardized logistic regression. For every script, V is its mean log-loss on the n validation rows. *Optimism* is validation gain minus true gain. One SU is $\sigma_0/\sqrt{n}$, where $\sigma_0$ is the standard deviation of the starting script’s log-loss on one row, over both the row’s input and its label, computed from the exact class probabilities. So one SU is the standard error of the starting script’s validation score. The *true share* is the true gain summed over loops divided by the validation gain summed over loops.

An edit *truly improves* if its true gain over its parent, ΔT, exceeds a threshold δ that was fixed before any LLM data existed. δ is the larger of two terms: 5 paired Monte Carlo standard errors of ΔT, and 1% of the task’s *headroom* at admission (Supplement S2.4, S2.6). The headroom is the starting script’s true risk minus the lowest true risk that a fixed library of recipes, tuned on true risk, reaches [22-25]. A *false promotion* is an accepted edit that does not truly improve. The *false-promotion rate*, FPR, is their share among accepted edits. It is a false discovery rate, not a false-positive rate.

## 3.4 Gates and matched acceptance

Greedy acceptance keeps every edit whose validation loss improves, however slightly, unless the prediction-time cap blocks it, so it keeps many false promotions. An *acceptance gate* is a stricter test that an edit must also pass to be kept, or *promoted*. We compare ten gates, most of them adapted from earlier work (Table 1). None of them reads the truth. The guarantees of Thresholdout [1] and REUSE [4] for a reused holdout assume that the proposer learns about the holdout only through their answers. Our proposer saw every validation score, so these guarantees do not apply here. We compare the two gates only by the edits they promote. Gate 1, *effect-size gating*, promotes an edit only if its validation gain exceeds one standard error. It is the reference against which the others are compared.

We scored the gates *offline*. For every edit that the main loops accepted, we computed whether each gate would have promoted it and checked that decision against the edit’s true-gain label. A stricter gate lowers its false-promotion rate simply by promoting fewer edits. So we compare gates at *matched acceptance*. Besides its yes-or-no rule, each gate gives every edit a score, higher when a true improvement is more likely. At matched acceptance, each gate promotes its highest-scoring edits, up to the share that effect-size gating promotes. Each such cut is set after the loops have run, from all the edits being compared at once. It is a way to compare gates, not a rule that a loop could run as it goes. A gate’s *FPR difference* is its false-promotion rate minus effect-size gating’s on the same edits, so a negative value is better. We state a gate’s advantage in percentage points, or *points*. An FPR difference of −0.05 is an advantage of 5 points, for example a false-promotion rate of 45% against 50%. Four costly gates, marked * in Table 1, were scored on a fixed 50% sample of the loops, each against effect-size gating on its own edits. The other six, the *every-edit gates*, were scored on every accepted edit.

Offline scoring ignores that a gate changes the loop’s path: a gated loop keeps other scripts and so receives other proposals. So the two gates with the lowest mean FPR difference at $n = 200$ and 2,000, fresh-seed replay and training CV, also ran *online*, inside loops. Each ran on 6 of the 12 tasks, drawn by a fixed rule before the main runs, at $n = 200$ and 2,000 with 10 draws each. That makes 120 *gated loops* per gate, 240 in all, each paired with the main loop on the same draw. Each online gate used its own rule from Table 1. A gate failure counted as a rejection.

***Table 1.*** *The ten acceptance gates. dV is the edit’s validation gain over its parent script. * Scored on a 50% sample of the loops. † Makes LLM calls.*

| Gate | Promotes an edit when | Reads |
| --- | --- | --- |
| 1. Effect-size, the reference [6] | dV exceeds its standard error, $sd(d)/\sqrt{n}$, where d is each validation row’s change in loss | validation rows |
| 2. Split validation | the validation loss improves on both halves of the validation rows, the even and the odd rows | validation rows |
| 3. Training CV* | the 5-fold cross-validation gain on the training rows is above 0 at 95% one-sided confidence | training rows |
| 4. Fresh-seed replay* [26] | over 3 retrainings with new random seeds, dV is above 0 at 95% one-sided confidence | validation rows, retrained models |
| 5. Thresholdout [1] | the gain on the training rows is above 0. If it differs from dV by more than a noisy threshold, dV plus random noise decides instead | training and validation rows |
| 6. REUSE sign test [4] | a one-sided sign test on the rows that flip between parent and edit passes at half the error level that REUSE assigns to each round | validation rows |
| 7. Bonferroni-McNemar [4] | McNemar’s one-sided test on per-row errors passes at level 0.05/K, a correction for K proposals | validation rows |
| 8. LLM judge† [27] | Claude Haiku 5.5 [28] states a probability above 0.5 that the edit truly improves by a meaningful amount | parent script, the change, a data summary |
| 9. Fresh-agent recovery*† [29] | gpt-6-luna, given the parent but not the run’s history, tries 3 times to improve it, and the lower confidence bound of the tries’ mean dV is above 0 | validation rows, new proposals |
| 10. Compress-and-reproduce*† [30] | gpt-6-luna describes the edit in 32 tokens, a fresh gpt-6-luna session implements the description 3 times, and the lower confidence bound of the copies’ mean dV is above 0 | validation rows, the copies |

## 3.5 Real-data runs

On the six real datasets, 120 loops ran with the main loops’ design: 6 datasets, 2 validation sizes and 10 draws. The two online gates ran 120 more gated loops at n = 200. The transfer test in §4.5 uses the six every-edit gates.

## 3.6 How we estimate and test

Every estimate comes with an interval from a two-stage cluster bootstrap. A bootstrap recomputes the estimate on many resamples of the data, and the interval comes from the spread of the results. The clusters are the tasks: the bootstrap first resamples tasks, and then loops within each resampled task. The interval therefore reflects variation both between tasks and between loops. On real data the bootstrap resamples datasets instead of tasks. Intervals are at 95%, except those of the eight tests below, whose levels a multiple-testing correction sets. An estimate *cannot be told from zero* when its interval includes 0, and one arm or gate cannot be told from another when the interval of their difference does.

Before the main runs, we pre-registered the analysis plan and eight predictions, each with a threshold [9]. The predictions never changed. We tested each prediction once, after all pre-registered loops had run. A prediction was confirmed only if it passed on both the bootstrap and a mixed model. A mixed model is a regression that gives each task its own baseline level. The prediction that the gates’ order transfers to real data has no mixed model, so it used the bootstrap alone. Eight tests give eight chances of a lucky pass, so a Holm correction [31] raised the bar for passing. It was set to keep the chance of any false confirmation among the eight tests at or below 5% (Supplement S6).

A second program recomputed the eight tests and the further comparisons specified in advance. A separate Claude session wrote it without reading the analysis code, so the two programs share no analysis code. Other programs recomputed, from the runs’ raw records, every other number that the paper then filled in from a result file. They were built from written definitions, without reading the analysis code or its results. Their numbers were compared with the printed ones by match rules fixed in advance. All 1,411 recomputed numbers matched: 1,407 exactly as printed, and the other 4 within their rule’s tolerance. Numbers added to the paper after this check were re-derived separately, by blind programs (Supplement S6.8). The match shows that each written analysis was coded as written, not that it is right. Two caveats apply: constants were compared with their source text rather than recomputed, and some checks were not fully blind (Supplement S6.8). The numbers typed into the text, such as counts of tasks and loops, were checked against the committed records instead.

# 4 Results

Unless stated otherwise, results concern the main loops: gpt-6-luna, full-score feedback, greedy acceptance, $K = 100$ and 12 tasks. Two of our eight pre-registered predictions were confirmed. With 2,000 or more validation rows, no gate beats effect-size gating by more than 5 points (§4.3). And the CV-only arm reaches at least 70% of the main loops’ true gain at $n = 200$ (§4.4). Six predictions were not confirmed. Three concerned the size of optimism. First, at least half of the validation gain at $n = 200$ would be optimism. Second, optimism in nats would fall in proportion to $1/\sqrt{n}$, so that it stays constant in SU. Third, gpt-6-luna’s optimism would lie within 0.5 SU of TPE’s (§4.1). The other three concerned gates. First, the better of two gates, split validation and fresh-seed replay, would beat effect-size gating by at least 5 points at n = 200 (§4.3). Second, the gates’ order would transfer to real data with a rank correlation of at least 0.5. Third, the gate chosen on the SCM tasks would cut real false promotions by at least 30% (§4.5). Supplement S6 and S10 give the full record.

## 4.1 How much of the validation gain is real?

Most of the summed validation gain is true gain at n = 200, and nearly all of it at n = 2,000 and 20,000 (Table 2). Optimism is below one SU at every n: the validation gain overstates the true gain by less than one standard error of the starting script’s validation score. Its point estimates are smaller at larger n, and its intervals at n = 2,000 and 20,000 include 0. The loops close nearly all of the headroom at every n (Supplement S7.2).

***Table 2.*** *The main loops at each validation size n, 120 loops per n, with 95% intervals. A true share above 1 means negative optimism. One SU shrinks as n grows, so true gain is compared across n in nats: 0.1085, 0.1136 and 0.1130.*

| n | True share | Optimism, SU | True gain, SU | FPR |
| ---: | --- | --- | --- | --- |
| 200 | 0.8796 [0.8273, 0.9309] | 0.3786 [0.2192, 0.5435] | +2.77 [+2.20, +3.35] | 0.7022 [0.6684, 0.7326] |
| 2,000 | 0.9813 [0.9590, 1.0042] | 0.1697 [−0.0424, 0.3887] | +9.17 [+7.30, +10.94] | 0.6955 [0.6638, 0.7253] |
| 20,000 | 0.9969 [0.9897, 1.0042] | 0.0887 [−0.1063, 0.2810] | +28.85 [+23.06, +34.75] | 0.7244 [0.6970, 0.7483] |

This is far less overfitting than we expected. We had predicted 1-4 SU of optimism at K = 100. Pooled over n, optimism is 0.2124 [0.0663, 0.3602] SU. We expected more because each loop compares 100 proposals on the same validation rows, which leaves much room for lucky picks. For this proposer and these tasks, then, the total gain a loop reports at K = 100 is mostly real, even with 200 validation rows.

Yet most accepted edits do not truly improve. At n = 200, 2,834 of the 4,036 accepted edits are false promotions. Most accepted edits are false promotions at larger n too (Table 2). A false promotion is an edit whose true gain over its parent is at most $\delta$, so it can still have a small true gain.

Of the 2,834 false promotions at n = 200, 1,772 had a small but clear true gain, 56 could not be told from no change, and 1,006 made the model clearly worse. Here a change is clear when it is more than 1.96 Monte Carlo standard errors of $\Delta T$ from zero, so a clear change can still be very small. How many edits count as false promotions also depends on $\delta$. At n = 200, the FPR is 0.7022 with $\delta$ as defined, 0.2735 with the standard-error term alone, and 0.7822 with a headroom term of 2% instead of 1% (Supplement S7.2).

The total gain is still mostly real because the truly improving edits, a minority, carry nearly all of it. At n = 200, the 1,202 truly improving edits carry 99.9% [98.2%, 102.2%] of the accepted edits’ summed true gain. The interval passes 100% because the false promotions’ summed true gain may be negative. A false promotion adds 0.0001 SU of true gain on average, against 0.28 SU for a truly improving edit. At n = 2,000 and 20,000, the truly improving edits carry 97.1% and 95.9% of the summed true gain. So a list of a loop’s kept edits, read as discoveries, would mostly list edits that did not truly improve the model.

Greedy acceptance is still far better than chance. Had the loop accepted the same number of proposals at random, its FPR at n = 200 would have been about 0.855, the share of all valid proposals that do not truly improve. We also place greedy acceptance on a *selection-quality* scale. It measures the true gain that the accepted proposals carry, from 0 for random selection at the same rate to 1 for an oracle that accepts exactly the truly improving proposals. The oracle may accept fewer or more proposals than the rule, so a rule can score above 1, or fall short of 1 even with perfect choices. Greedy acceptance scores 0.86 at n = 200 and 0.95 at n = 20,000 (Supplement S7.5).

The instrument does register overfitting driven by feedback alone. The boosting attack, a scripted submitter that gains on validation in this way, has 5.36 to 5.73 SU of optimism per task and n. Its SU is the standard error of its own accuracy score (Supplement S7.1; Figure 2 shows its pooled mean per n).

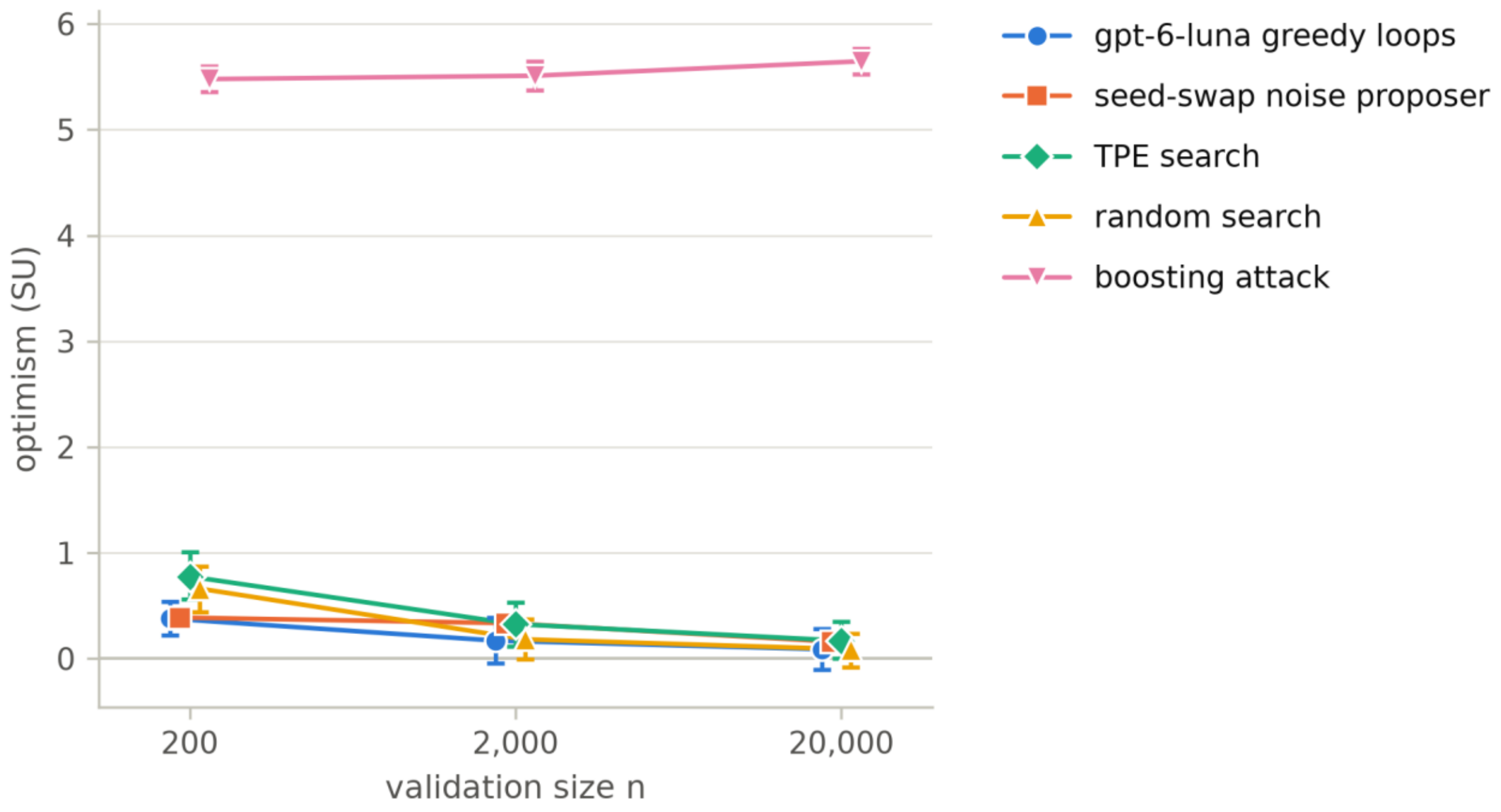

***Figure 2.*** *The LLM loops’ optimism is far below that of an attack that overfits on purpose. Mean optimism in SU against n at K = 100, with 95% intervals. The attack ran on 4 of the 12 tasks. It is scored on accuracy, so its SU is the standard error of its accuracy on n rows. The other series are scored on log-loss.*

**Against the controls.** At n = 200, gpt-6-luna’s optimism cannot be told from the seed-swap noise proposer’s: the difference is −0.0095 [−0.1867, 0.1595] SU. The optimism estimates of TPE and random search are higher than gpt-6-luna’s (Figure 2), and gpt-6-luna’s true gain exceeds TPE’s by 1.1096 [0.7550, 1.4400] SU. Paired by task and draw, gpt-6-luna’s optimism is below TPE’s by less than 0.5 SU, but the interval of the difference reaches beyond 0.5 SU, so the predicted parity is not shown (Supplement S7.3). So in these loops, an LLM free to rewrite the whole script showed no detectable extra optimism over these simpler proposers.

**In longer loops, optimism grows with the number of proposals.** In the 24 loops with a budget of $K = 300$, the mean per-loop slope of optimism against $\log K$ is 0.1016 [0.0444, 0.1474] SU per unit of $\log K$. At $n = 200$ and $K = 300$, optimism reaches +0.76 [+0.30, +1.23] SU, on 8 of these loops, 1 of which stopped early. So the small optimism at $K = 100$ should not be taken to hold for longer loops.

Most of the true gain came early. At $n = 200$, proposals 31-100 brought +0.21 SU of true gain on average, against +2.04 SU from the first 10. Later gains were also less often real. At $n = 200$, the true share fell from 0.9476 in proposals 1-10 to 0.5298 in proposals 31-100, and the FPR rose from 0.2331 to 0.8806. In the longer loops at $n = 200$, proposals 101-300 brought only +0.06 [−0.05, +0.18] SU (Supplement S7.2).

Optimism on the placebo validation set could not be told from 0 at any $n$. This check has too little power, though, to detect a bias as small as the optimism at $n \geq 2{,}000$ (Supplement S7.1).

## 4.2 Where does the optimism come from?

Optimism has two possible sources. *Selection on noise* is the luck of picking. Even if every proposal were fixed in advance, keeping those with the best validation scores would favor proposals whose scores happen to be too good. *Loop adaptivity* is everything else: later proposals depend on earlier scores, through the scripts the loop kept and the scores the proposer read. Loop adaptivity includes the *greedy ratchet*. Once a lucky edit is kept, every later script builds on it and inherits its luck, even if the proposer ignores the scores. So adaptivity belongs to the loop as a whole, not only to the proposer’s choices.

We estimate selection on noise with a replay. For each loop, we replay its acceptance rule over its logged proposals, but score them on the 30 shadow validation sets, whose noise the loop never saw (§2.3). Each proposal is compared with the script that the replay keeps at that point, even when the loop built it on another script. Nothing is retrained, so the replay’s optimism comes only from choosing among fixed proposals on noisy scores. Loop adaptivity is what is left: the loop’s optimism minus this part.

At $n = 200$ and $K = 100$, the two parts have similar point estimates. Selection on noise is +0.19 [+0.13, +0.23] SU and loop adaptivity +0.19 [+0.01, +0.37] SU, and both intervals exclude 0 (Figure 3). At larger $n$, and earlier in the loops, the intervals for loop adaptivity include 0. As a check, the seed-swap noise proposer, whose proposals read no score and never build on the kept script, should show no adaptivity. Pooled over $n$, it shows −0.02 [−0.05, +0.02] SU.

Does gpt-6-luna itself shape its edits to the scores it reads? Its adaptivity cannot be told from that of the random-edit chain, whose edits ignore every score. Pooled over $n$, the difference is +0.01 [−0.07, +0.08] SU. But the chain’s edits are much larger and its acceptance rule differs, so this comparison cannot settle the question.

The split bears on two readings in earlier work. AIRA_2 reads the gap between validation and test scores as evaluation noise [32], while Bertran, Roth and Wu argue that winning strategies are simple and so do not overfit [30]. At n = 200 and K = 100, our estimates find both lucky picks and loop adaptivity. At n = 2,000 only selection on noise is detectable, and at n = 20,000 neither part is. Our split settles neither reading (Supplement S9.4).

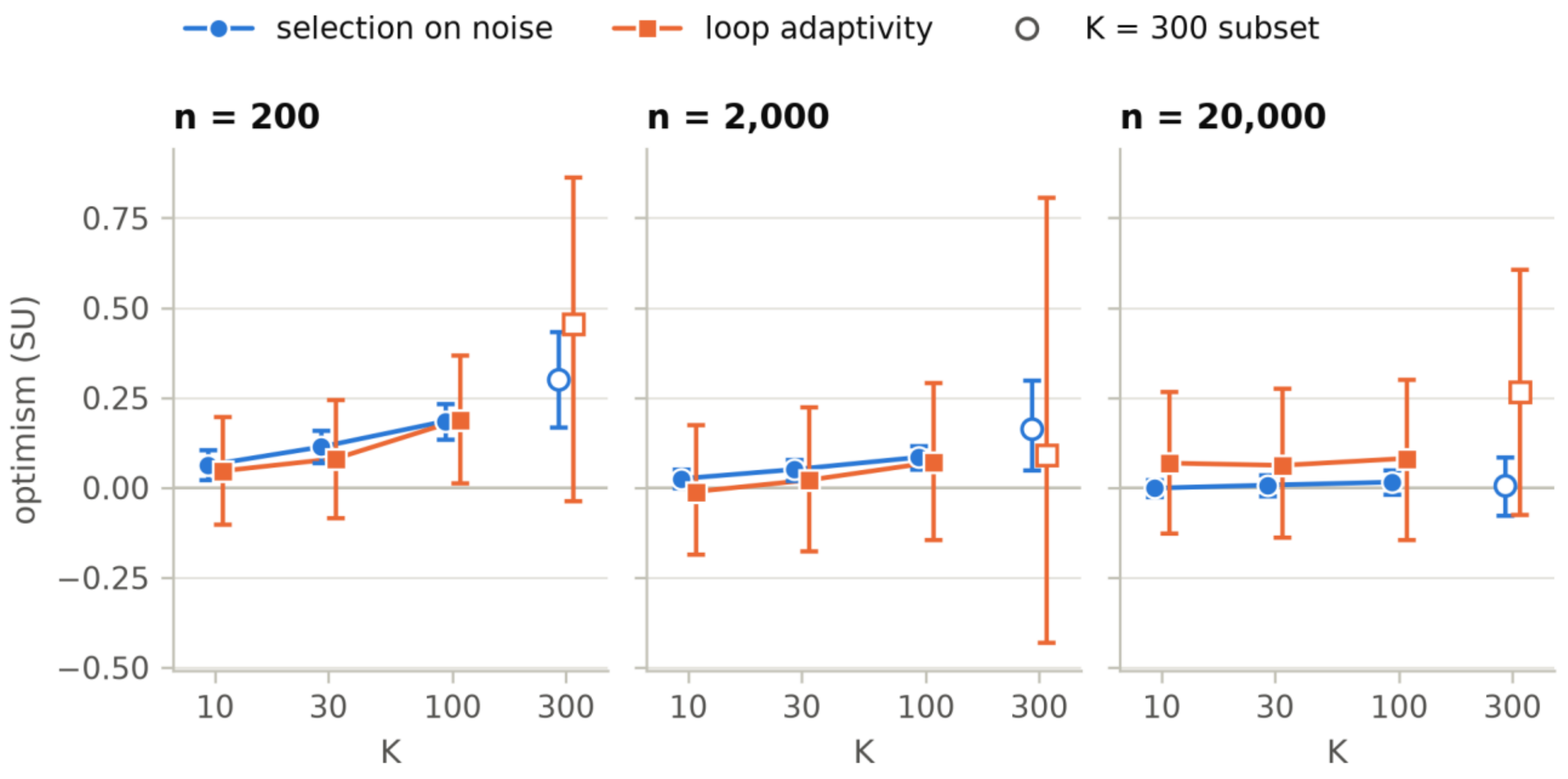

***Figure 3.*** *At n = 200 and K = 100 the two parts of optimism have estimates of similar size, but elsewhere loop adaptivity cannot be told from zero. Selection on noise from the shadow replay and loop adaptivity as the remainder, in SU against the number of proposals K, one panel per n, with 95% intervals. Hollow points are the loops with a budget of K = 300.*

## 4.3 Which gates catch false promotions?

With 2,000 or more validation rows, no gate we tested beats effect-size gating by a clear margin. With 200 rows, five gates pass fewer false promotions than it, but none is confirmed to do so by a clear margin. We fixed the margin in advance at 5 points: a gate counts as clearly better only if its false-promotion rate is at least 5 percentage points below effect-size gating’s, at the same acceptance rate. At n = 200, only 0.298 of the edits the main loops accepted truly improve, so there are many false promotions to catch.

**At n ≥ 2,000,** pooled over n, the best gate is split validation. Its advantage is +0.1 points, with an interval that includes 0 and stays below 5 points. Every other gate passes more false promotions than effect-size gating, with intervals above 0 (Figure 4). So with thousands of validation rows, at matched acceptance, retraining the edit, cross-validating it or asking an LLM judge did not beat effect-size gating on this proposer’s edits.

**At n = 200,** effect-size gating promotes 0.465 of the accepted edits, with an FPR of 0.520 [0.452, 0.578]. Five gates have lower FPRs at the same acceptance rate, each with an interval below 0. Their FPR differences are −0.104 for training CV, −0.078 for fresh-seed replay, −0.041 for Thresholdout, −0.041 for REUSE’s sign test and −0.031 for split validation. We had predicted that the better of two gates, split validation and fresh-seed replay, would be at least 5 points better. That gate, fresh-seed replay, gains 7.8 points, but its interval reaches below 5 points, so the prediction is not confirmed. Training CV has the lowest estimate, but we had not named it in advance, so its lead needs confirmation in a new test. The LLM judge and compress-and-reproduce cannot be told from effect-size gating at n = 200, and Bonferroni-McNemar and fresh-agent recovery pass more false promotions. So with a small validation set, several stricter gates catch false promotions that effect-size gating lets through. Those that retrain the edit or cross-validate it on the training rows had the lowest FPR differences.

**Inside loops.** In the 240 gated loops, both online gates cut false promotions. Gated minus the paired greedy loops, the change in FPR is −0.1528 and −0.1640 for fresh-seed replay at n = 200 and 2,000, and −0.3944 and −0.3748 for training CV, each with an interval below 0. Their effect on true gain cannot be told from zero, but the intervals are wide: the widest runs from −0.3291 to 0.6949 SU. So gating inside a loop removed many false promotions, with no detectable change in true gain. At n = 200, fresh-seed replay kept 0.578 of the edits that greedy acceptance would have kept on the gated loops’ own paths, and training CV kept 0.296 (Supplement S8.3).

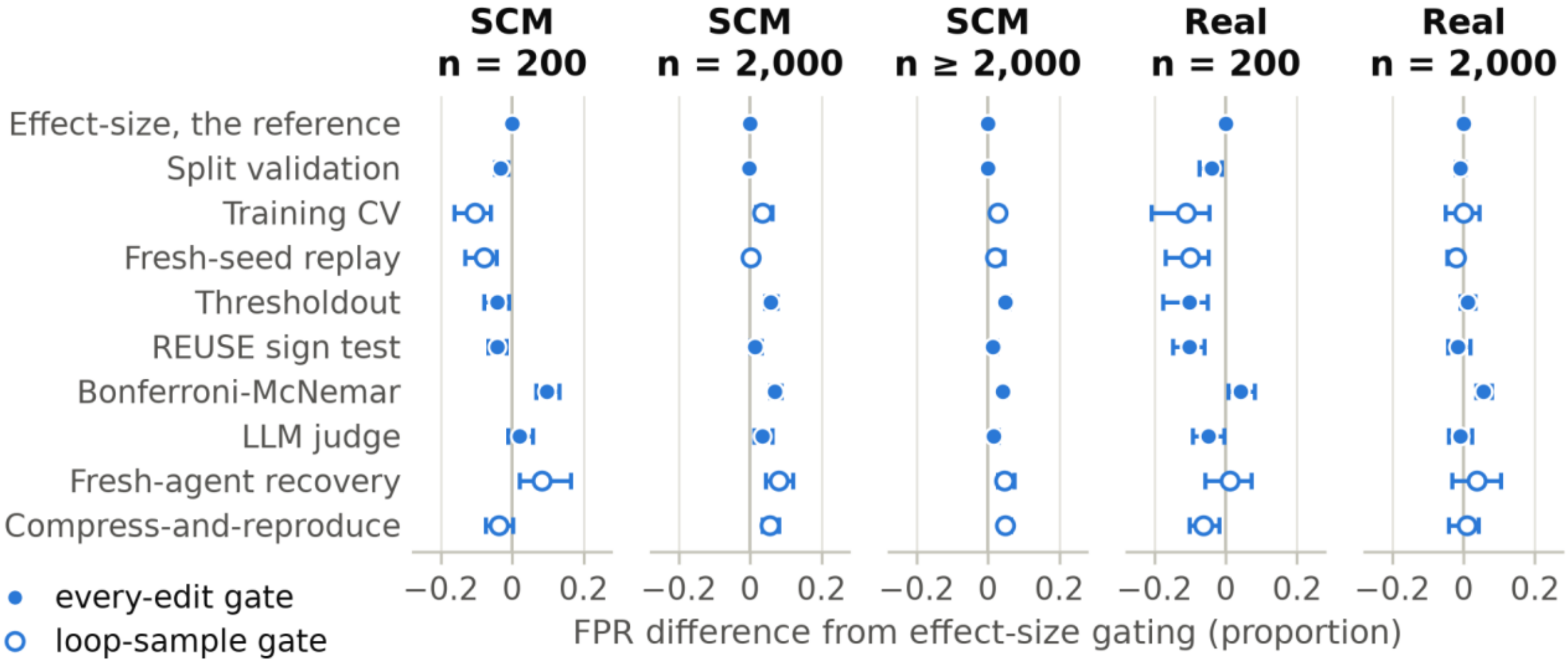

***Figure 4.*** *At n = 200, several gates pass fewer false promotions than effect-size gating, but at n ≥ 2,000 none does by a clear margin. Each point is a gate’s FPR minus effect-size gating’s at matched acceptance, with a 95% interval, so below 0 is better. The last two panels are the real datasets.*

## 4.4 Does the loop need the validation score?

Not for most of its true gain. Never shown a validation score, the same proposer reaches at least 70% of the main loops’ true gain, on 120 task-draw pairs at n = 200 and K = 100. Its true gain, +2.79 [+2.19, +3.41] SU, is close to the main loops’ +2.77 SU (Table 2). Its optimism is +0.03 [−0.15, +0.20] SU, an interval that includes 0. This is expected: the arm never uses the validation set to accept an edit, so nothing selects on the validation set’s noise.

This matters because the validation score is the channel through which a loop overfits its validation set. Leaving it out of both feedback and acceptance removes that channel, and for this proposer at $n = 200$ the loop still kept at least 70% of the true gain.

## 4.5 Does the gate ranking transfer to real data?

This is not settled. On the SCM tasks, the intervals of §4.3 sort the gates into groups: better than, similar to and worse than effect-size gating. They do not give a full order. We test whether the order of the gates’ point estimates holds on the six real datasets. The measure is a rank correlation, Kendall’s $\tau$-b, between the SCM and the real FPR differences of the six every-edit gates, averaged over $n = 200$ and 2,000. $\tau$ leaves out the four costly gates. They were scored on a 50% sample of the loops, each against effect-size gating on its own edits, so their values do not rest on the same edits. $\tau$ is 0.66, but its interval reaches down to 0.33, below the predicted 0.5 (Supplement Figure S8.2). The last two panels of Figure 4 give each gate’s FPR difference on the real data.

The gate chosen for real data, split validation, cuts real false promotions, but by less than we predicted. It was the every-edit gate ranked highest on the SCM tasks by the rule that chose the online gates. Offline, pooled over n and at its own acceptance rate, it lowers the real FPR by 9.8% relative to greedy acceptance. Its interval excludes 0, but the estimate falls short of the predicted 30%. Inside loops at $n = 200$, both online gates lower the real FPR. Gated minus greedy, the difference is −0.2027 [−0.2698, −0.1303] for fresh-seed replay and −0.5543 [−0.6326, −0.4603] for training CV. So inside loops on real data too, both gates had a lower false-promotion rate than greedy acceptance, while accepting far fewer edits. Fresh-seed replay kept 0.483 and training CV 0.170 of the edits that greedy acceptance would have kept on the gated loops’ own paths (Supplement S8.3). Which gate is best there is not settled.

At $n = 200$, the real loops’ point estimates of optimism, +0.57 SU, and of FPR, 0.807, are higher than on the SCM tasks, +0.38 SU and 0.7022. No test compares these points, and real truth and $\delta$ are defined differently (§2.6, §6), so this only hints that the synthetic tasks may understate how much a loop overfits real data.

## 4.6 Do the findings hold for other proposers?

Two more proposers ran the main loops’ design on a subset of settings. GLM-5.3 [33] is an open-weight model, run at low reasoning effort. It was chosen as the second proposer from five candidates, among them Claude Haiku 5.5 (Supplement S4.3). Claude Sonnet 5.5 [34] is a closed-weight model, run at medium effort (Supplement S4.9). Each ran 60 loops with $K = 100$, one on each of 60 *settings*. A setting is a task, a draw and a validation size:

here 6 tasks, 5 draws, and n = 200 and 2,000. gpt-6-luna’s main loops include a loop on each of the same 60 settings, so Table 3 compares the three proposers setting by setting.

GLM-5.3 differs most from the other two proposers. On these settings at n = 200, it is the only one whose optimism interval excludes 0, and it closes less of the headroom. Sonnet 5.5’s true gain cannot be told from gpt-6-luna’s, and it exceeds GLM-5.3’s by +0.60 [+0.17, +1.11] SU at n = 200 and +1.30 [+0.29, +2.53] SU at n = 2,000, paired by setting. Yet all three show the pattern of §4.1: optimism below one SU, positive true gain, and most accepted edits not truly improving. So on these settings, that pattern does not depend on which of the three proposers runs the loop.

***Table 3.*** *The three proposers on the same 60 settings at K = 100, with 95% intervals. Headroom closed is the share of the gap between the starting script and the tuned reference of §3.3 that the loop closes.*

| Proposer | n | Optimism, SU | True gain, SU | Headroom closed | FPR |
| --- | ---: | --- | --- | --- | --- |
| Sonnet 5.5 | 200 | +0.13 [−0.15, +0.43] | +2.72 [+1.87, +3.51] | 0.95 [0.89, 0.99] | 0.67 [0.60, 0.73] |
| gpt-6-luna | 200 | +0.24 [−0.08, +0.60] | +2.84 [+2.09, +3.56] | 0.99 [0.94, 1.07] | 0.69 [0.64, 0.74] |
| GLM-5.3 | 200 | +0.48 [+0.13, +0.83] | +2.12 [+1.61, +2.65] | 0.74 [0.62, 0.86] | 0.67 [0.60, 0.72] |
| Sonnet 5.5 | 2,000 | −0.03 [−0.26, +0.20] | +9.14 [+6.59, +11.61] | 1.01 [0.95, 1.07] | 0.71 [0.65, 0.76] |
| gpt-6-luna | 2,000 | −0.07 [−0.35, +0.21] | +9.03 [+6.89, +11.16] | 1.00 [0.89, 1.11] | 0.70 [0.64, 0.77] |
| GLM-5.3 | 2,000 | 0.00 [−0.25, +0.27] | +7.84 [+6.05, +9.74] | 0.87 [0.74, 0.97] | 0.66 [0.60, 0.71] |

# 5 Related work

Earlier work measures loop overfitting on finite held-out sets. The gate evaluations we found score gates against finite held-out sets, reference samples, Monte Carlo references, nulls known by construction or planted truth, or against known truth for proposals that no LLM writes (Supplement S1.1). The one exception, The Observable Garden [35], scores its LLM agents’ choices against exact truth, but they are trading rules picked from a fixed class, not predictive models that an LLM writes and trains. Our true risk also averages over a large finite set of inputs, as a reference sample does, but it uses no sampled labels or simulated outcomes. No research that we found uses true risk computed from exact class probabilities for the predictive models that LLM machine-learning research loops train, at matched acceptance.

**Adaptive reuse and loop overfitting.** Our search controls ask what the LLM adds beyond hyperparameter search, which can itself overfit validation [7]. Bertran, Roth and Wu [30] find that winning strategies compress to a few dozen tokens and that one-bit feedback does as well as full scores. They draw no fresh samples, sweep no small validation sizes and compare no gates. AIRA_2 [32] reads earlier agents’ apparent overfitting as evaluation noise. Finite held-out sets cannot cleanly separate noise from adaptive overfitting. Our split of optimism in §4.2 addresses this.

**Known-truth environments.** Task builders for ML agents, such as SandMLE [36], score on finite test splits or answer files, or know no optimum. A few AutoResearchExam tasks, among them [37], score against true values from a known process, but on finite samples from it. CausaLab [38] hides a random SCM and CausalDS [39] draws fresh ones, but both score hypotheses or causal answers, not predictive risk. A hidden random SCM is therefore not new by itself. What Bottomless adds is the exact $P(y \mid x)$ at every input.

**Gate evaluations.** Li [40] finds that more elaborate acceptance rules add little for LLM proposers. BRIDGE [41] is the nearest work on gate comparison at matched counts and on transfer. Its truth is a locked reference sample, 100,000 rows on its synthetic tasks and 468 to 100,000 rows on real data, with candidates from a fixed grid, no LLM and no loop. Backtest Overfitting Lab [42] compares overfitting filters against Monte Carlo truth for an LLM’s trading strategies. It does so over whole runs, with no gate on each proposal and no matched acceptance.

**The closest items.** Lamb [43], the closest design, compares gates on Claude’s rewrites of a small hand-written classifier. It trains no ML models, and its truth is a finite set from a shifted distribution, with one validation-set size and no matched acceptance. In LLM prompt-rewriting loops, Hu and Tang [44] split the overstatement into regression to the mean and incumbent error. They find no acceptance rule better than greedy over whole runs, with acceptance not matched. The Observable Garden [35] judges one gate against exact truth on its trading rules, so exact truth alone does not set our study apart. It has no gate on each proposal and no validation-size sweep. Evidence-Gated Research [45] scores acceptance rules against known true effects. Its arXiv version, v1, has no LLM proposer. Hu and Tang [44] and Harness-Delta Attribution [46] also decompose loop gains, but on finite sets. Supplement S1 covers further items.

# 6 Limitations

**Scope.** Every pre-registered result concerns one proposer, gpt-6-luna, at $K = 100$. All but the CV-only comparison use full-score feedback and greedy acceptance. Each step makes one proposer call, so the results may not hold for agents that make many calls per step. Optimism grew with $K$ in the small set of longer loops (§4.1), so the $K = 100$ results may not hold for longer loops. The tasks are binary and synthetic, from designed SCM families in which every variable except the target is observed. An admission rule kept only tasks on which a loop had room to improve, so the true share describes tasks with such room (Supplement S9.2). The loops could not use pretrained tabular models. So the results describe selection dynamics and proposal quality on such tasks, not research creativity. An LLM that labeled the main strategy of gpt-6-luna’s proposals in the main loops read most of them as combining, swapping or tuning models, and only 0.2% as encoding a guess about how the data were generated, which the proposer’s prompt does not reveal (Supplement S8.6). The results do not show that LLM research loops in general overfit little. The intervals rest on only 12 tasks. Several analyses go beyond the eight pre-registered predictions and are exploratory: the pooled optimism, how the true gain splits over the accepted edits, how the false promotions divide by the size of their true change, the FPR at other values of $\delta$’s headroom term, the gains along the loop by phase and by task, the decomposition of optimism, selection quality, the other comparisons with controls, the CV-only arm’s own optimism and true gain, online gating, the loops run to $K = 300$, the comparison of real and synthetic loops, the other proposers’ arms and the strategy labels. Supplement S6 gives the details, and S9.3 lists the choices made after data had been seen. Supplement S10 lists every amendment and departure from the registered plan.

**Controls and other arms.** The controls ran without the prediction-time cap, under a slightly different acceptance rule, so their differences from the LLM loops may not come from the LLM. The CV-only arm changed two things at once, what the proposer sees and how edits are accepted, so it does not show what hiding the score alone would do (Supplement S4.4, S9.1). Its cross-validation ran in one container with the proposal’s code, so a proposal could have read the held-out folds’ labels. Training CV ran its cross-validation the same way. A screen run after the tests flagged none of the arm’s proposals and none of the edits training CV scored (Supplement S4.4, S8.2). The GLM-5.3 and Sonnet 5.5 arms cover 6 of the 12 tasks, and some of their run settings differ from gpt-6-luna’s (Supplement S8.5). The test that chose the second proposer did not state whether it was one- or two-sided. After its result was seen, it was read two-sided, which kept GLM-5.3; read one-sided, it would have picked Claude Haiku 5.5.

**Real data.** The transfer test rests on six datasets and six gates, so it had little power to confirm transfer. Real truth is a finite test pool. The real $\delta$ uses a reference tuned on validation rows rather than on truth. Electricity’s draws ignore its time order (Supplement S3).

**Offline scoring.** The gate scores, selection quality and the split of optimism were computed offline, on the proposals the loops actually made. A different decision would have kept other scripts, and the proposer would then have made other proposals. So loop adaptivity in §4.2 is a remainder, not an effect that an experiment isolated. Only two gates ran inside loops, on 6 of the 12 tasks. The gate rules were frozen before scoring, so no gate was tuned to these data. Fresh-seed replay and training CV were scored on a slower machine, with time limits converted by a timing factor. A time-out counts against the edit, which leans both gates against heavy edits. Fresh-seed replay’s reading at $n = 20{,}000$ is sensitive to that factor (Supplement S6.3, S8.1, S9.2).

# 7 Discussion and conclusion

For gpt-6-luna’s loops on our synthetic tasks, most of the validation gain was real, and optimism was far smaller than we had predicted. Yet most accepted edits did not truly improve the model beyond a small threshold fixed in advance. A loop’s total gain therefore deserves more trust than its kept edits read one by one. With 200 validation rows, gains also became less often real as a loop went on, so a loop’s total can be mostly real while its later gains are much less so. Optimism grew in longer loops, so these results should not be stretched beyond the budget we tested.

With thousands of validation rows, no gate we scored offline beat effect-size gating by more than a small margin. With 200 rows, several gates had lower false-promotion rates, with training cross-validation and fresh-seed replay the lowest. Confirming which gate is best needs a test that names these gates in advance. Inside loops, the two best offline gates cut false promotions with no detectable change in true gain.

Most of gpt-6-luna’s progress at 200 validation rows may not have needed the validation score. When the proposer never saw the score and the loop accepted edits by cross-validation on the training rows, it reached at least 70% of the true gain of the loops that saw every score. Its point estimate was close to theirs.

Several questions remain open. On real data, the gate chosen on synthetic tasks cut false promotions by less than we predicted, and whether the gates’ order transfers is not settled. How other proposers, feedback channels, acceptance rules and longer loops behave is also open. So is where the optimism comes from. Our estimates of selection on noise and loop adaptivity can both be told from zero only at $n = 200$ and $K = 100$. Packaging Bottomless as an environment for research agents is later work.

# Statements

**Author contributions and use of generative AI.** The author formulated the research question, decided the study’s design, its pre-registered hypotheses and its decision criteria, and directed the experimental program. Claude, an AI model by Anthropic used through Claude Code, implemented most of the experimental and analysis software and generated initial drafts of the manuscript. Additional AI-assisted review and separately implemented computational checks were used to identify errors.

The author personally reviewed the mathematics behind the class probabilities and true risk, verified the bibliographic references against their sources, and inspected representative experimental records. The author also checked the principal reported results against the committed result files and recomputed several of them from the underlying data. The author reviewed and revised the scientific interpretations and takes full responsibility for the methods, results and conclusions presented in this work.

Two Anthropic models also take part in the study: Claude Sonnet 5.5 as a proposer and Claude Haiku 5.5 as the judge gate. Claude wrote the prompt template that every proposer answers.

**Data and code.** The code and this paper’s supplement [10] are released on GitHub [47]. The repository holds the `bottomless` library, the study harness, the analysis code, the 12 task cards and the committed result summaries, all under the MIT license. The dataset of every proposal and the master seed follow in a later release. Before that release, the author will review it and check that the model providers’ terms allow redistributing their models’ outputs.

**Compute and spend.** Recorded API spend was $434.66, $149.02 of it on the Sonnet 5.5 arm. Calls of unknown cost are counted at their worst-case price. The paid runs recorded 2,548 CPU core-hours on the study’s two machines. Runs with no paid call, such as the scripted controls, are not in this total. The main loops used 1.536 CPU core-hours per loop, and no compute was rented.